\documentclass{applemlr}

\usepackage{amsmath}
\usepackage{enumerate}
\usepackage{algorithm}
\usepackage{algpseudocode}
\usepackage{amsfonts}
\usepackage{amsthm}
\usepackage{cleveref}
\usepackage{diagbox}
\usepackage{colortbl}
\usepackage{amssymb}
\usepackage{xspace}
\usepackage{wrapfig}
\usepackage{adjustbox}
\usepackage{tabularx}
\usepackage{booktabs}
\usepackage{mathtools}
\usepackage{tikz}
\usepackage{enumitem}
\usepackage{silence}
\usepackage{dsfont}
\usepackage{multirow}
\usepackage{makecell}
\usepackage{xfakebold}

\usepackage{amsmath,amsfonts,bm}

\def\eqref#1{equation~\ref{#1}}

\def\1{\bm{1}}

\DeclareMathAlphabet{\mathsfit}{\encodingdefault}{\sfdefault}{m}{sl}
\SetMathAlphabet{\mathsfit}{bold}{\encodingdefault}{\sfdefault}{bx}{n}

\definecolor{textgray}{HTML}{6E6E73}
\usetikzlibrary{positioning, calc}
\usetikzlibrary{decorations.pathmorphing}

\makeatletter
\patchcmd{\wrong@fontshape}{\@gobbletwo}{}{}{}
\makeatother
\numberwithin{equation}{section}
\makeatletter
\AtBeginDocument{
  \urlstyle{sf}
  
}
\makeatother

\definecolor{light}{RGB}{125, 125, 125}
\crefname{tcb@cnt@pbox}{code}{code}
\Crefname{tcb@cnt@pbox}{Code}{Code}
\crefname{assumption}{assumption}{assumption}
\Crefname{assumption}{Assumption}{Assumptions}

\newtcolorbox[auto counter]{pbox}[2][]{
  colback=white,
  title=Code~\thetcbcounter: #2,
  #1,fonttitle=\sffamily,
  fontupper=\sffamily,
  arc=2pt,
  colframe=bgcolor,
  coltitle=fgcolor,
  colbacktitle=bgcolor,
  toptitle=0.25cm,
  bottomtitle=0.125cm
}

\makeatletter
\newcommand\applefootnote[1]{%
  \begingroup
  \renewcommand\thefootnote{}%
  \renewcommand\@makefntext[1]{\noindent##1}%
  \footnote{#1}%
  \addtocounter{footnote}{-1}%
  \endgroup
}
\makeatother

\definecolor{cverbbg}{gray}{0.90}

\makeatletter
\AtBeginDocument{\providecommand*\CT@arc@{}}
\makeatother

\usetikzlibrary{arrows.meta}
\title{A Bag of Tricks for Training a Frontier LLM-Based 1B ASR Model}

\author{Shiladitya Dutta}
\author[\dagger]{Zakaria Aldeneh}
\author{Shaoen Qin}
\author{Loren Lugosch}
\author[\ddagger]{Zijin Gu}
\author[\dagger,\ddagger]{Tatiana Likhomanenko}

\affiliation{Apple}
\contribution[\dagger]{Core advising}
\contribution[\ddagger]{Work done while at Apple}

\abstract{
Public Automatic Speech Recognition (ASR) leaderboards are dominated by systems that attach an acoustic encoder to a pre-trained large language model (LLM). These models' training stages mirror those of LLMs: pre-training, supervised fine-tuning (SFT), and reinforcement learning (RL). Yet progress in state-of-the-art (SoTA) ASR models is almost exclusively documented through technical reports that omit many training and ablation details, leaving it unclear which decisions drive frontier performance. To address this gap in the literature, we build one such system end to end: CTC pre-training of the acoustic encoder, SFT of an adapter and language model decoder, and RL post-training of the decoder with GRPO. At each stage, we ablate and sweep the design space, reporting which architecture and training choices improve or degrade word error rate. The resulting model achieves SoTA performance on English ASR among competing systems in the $1$-billion-parameter class.}

\date{\sffamily\today}

\begin{document}

\maketitle

\section{Introduction}
    State-of-the-art (SoTA) performance in ASR is currently dominated by systems that couple an acoustic encoder to a pre-trained text language model \citep{granite,voxtral,qwen3asr}. Relative to Transducer \citep{transducer} and attention-based encoder-decoder \citep{las} systems, this formulation inherits the language modeling capacity and world knowledge of the text decoder, and it currently occupies the top of public ASR leaderboards \citep{openasr}. Alongside the change in architecture has come a change in how these systems are trained. Instead of using objectives such as CTC loss \citep{ctc} or transducer loss \citep{transducer}, recent SoTA LLM-based models instead adopt the three-stage structure of LLM training: large-scale pre-training, supervised fine-tuning (SFT), and  reinforcement learning (RL). 

    The strongest systems are documented in technical reports accompanying model releases instead of ablation-driven studies \citep{granite,voxtral,qwen3asr}. While valuable, these reports omit many details about the design decisions that drove performance. Meanwhile, architectural papers that investigate these questions are conducted at smaller scale and evaluated on a narrow band of datasets (e.g., LibriSpeech, \citealp{librispeech}) so it is unclear how their conclusions transfer to frontier-scale systems.

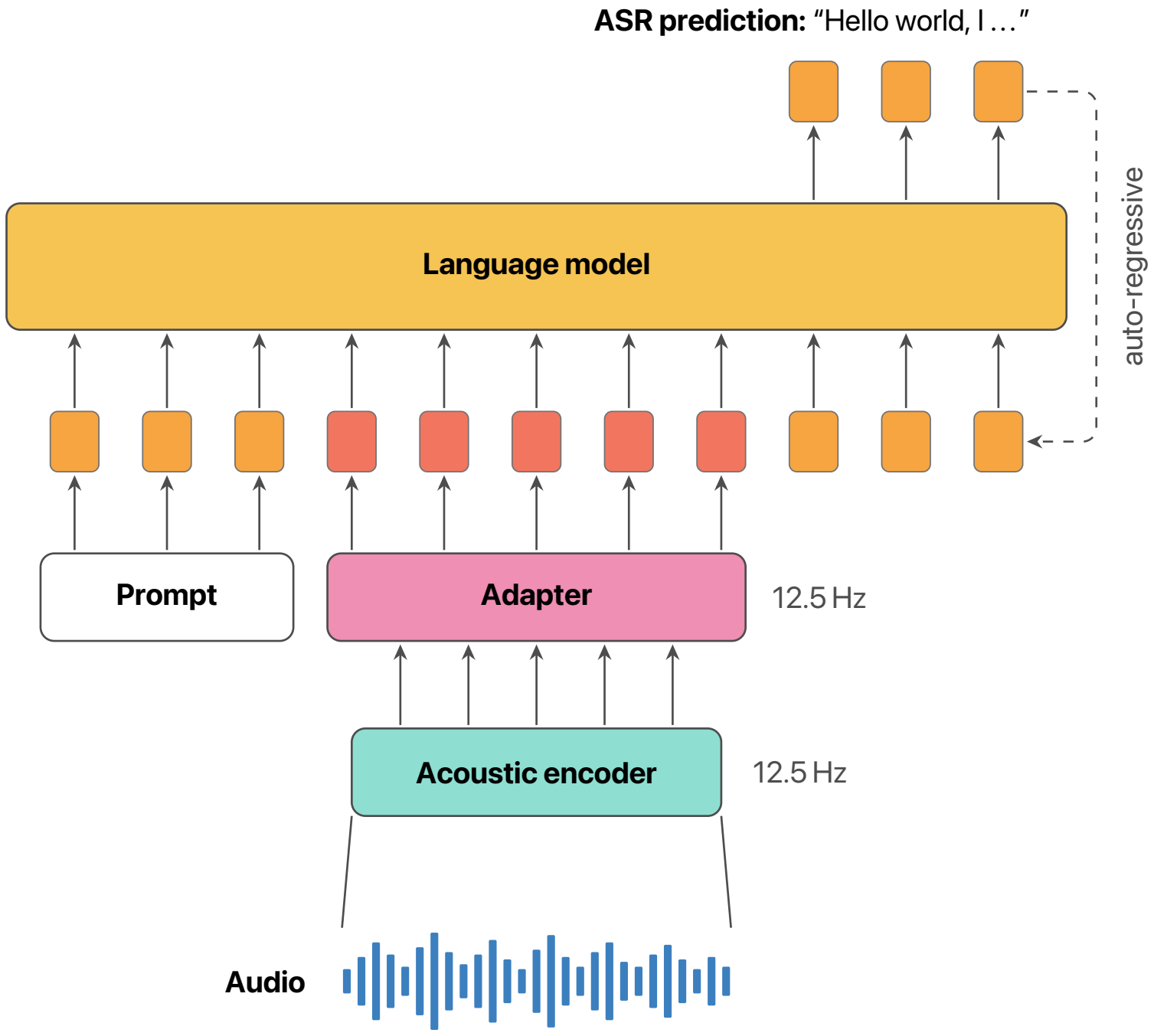
\begin{figure}[t]
        \centering
        \scalebox{0.84}{
\begin{tikzpicture}[
    font=\sffamily\normalsize,
    >={Stealth[length=1.6mm,width=1.4mm]},
    line/.style={line width=0.6pt, draw=black!70},
    module/.style={draw=black!70, line width=0.6pt, rounded corners=4pt, minimum height=0.9cm, align=center},
    tok/.style={draw=black!55, line width=0.4pt, rounded corners=2.2pt, minimum width=0.5cm, minimum height=0.62cm, inner sep=0pt},
    audiotok/.style={tok, fill=ctok},
    texttok/.style={tok, fill=ttok},
    flow/.style={->, line, shorten >=1pt, shorten <=1pt},
]
\definecolor{cenc}{HTML}{8EDFD2}
\definecolor{cada}{HTML}{EE8FB3}
\definecolor{clm}{HTML}{F6C453}
\definecolor{ctok}{HTML}{F2765F}
\definecolor{ttok}{HTML}{F7A541}
\definecolor{cwave}{HTML}{3C7FBF}

\def\yaud{0}
\def\yenc{2.15}
\def\yada{3.95}
\def\ytok{5.55}
\def\ylm{7.35}
\def\yout{9.15}

\foreach \h [count=\i from 0] in {0.25,0.5,0.8,0.55,0.3,0.7,1.0,0.6,0.35,0.55,0.85,0.45,0.25,0.65,0.95,0.5,0.3,0.6,0.8,0.4,0.3,0.55,0.75,0.45,0.25,0.5,0.3}
    \fill[cwave, rounded corners=0.4pt] ({-1.95+0.15*\i-0.04},{\yaud-\h/2}) rectangle ({-1.95+0.15*\i+0.04},{\yaud+\h/2});
\node[anchor=east] at (-2.25,\yaud) {\bfseries Audio};

\node[module, fill=cenc, minimum width=3.8cm] (enc) at (0,\yenc) {\bfseries Acoustic encoder};
\draw[line] (-1.9,\yenc-0.45) -- (-2.0,\yaud+0.55);
\draw[line] ( 1.9,\yenc-0.45) -- ( 2.0,\yaud+0.55);
\node[anchor=west, text=black!70] at (2.1,\yenc) {12.5\,Hz};

\node[module, fill=cada, minimum width=4.3cm] (ada) at (0,\yada) {\bfseries Adapter};
\node[module, fill=white, minimum width=2.6cm] (pro) at (-3.8,\yada) {\bfseries Prompt};
\node[anchor=west, text=black!70] at (2.3,\yada) {12.5\,Hz};
\foreach \x in {-1.4,-0.7,0,0.7,1.4}
    \draw[flow] (\x,\yenc+0.45) -- (\x,\yada-0.45);

\foreach \k in {0,1,2}   \node[texttok]  (i\k) at ({-4.75+0.95*\k},\ytok) {};
\foreach \k in {3,...,7} \node[audiotok] (i\k) at ({-4.75+0.95*\k},\ytok) {};
\foreach \k in {8,9,10}  \node[texttok]  (i\k) at ({-4.75+0.95*\k},\ytok) {};
\foreach \x in {-1.9,-0.95,0,0.95,1.9}
    \draw[flow] (\x,\yada+0.45) -- (\x,\ytok-0.31);
\foreach \x in {-4.75,-3.8,-2.85}
    \draw[flow] (\x,\yada+0.45) -- (\x,\ytok-0.31);

\node[module, fill=clm, minimum width=10.9cm, minimum height=1.3cm] (lm) at (0,\ylm) {\bfseries Language model};
\foreach \k in {0,...,10}
    \draw[flow] ({-4.75+0.95*\k},\ytok+0.31) -- ({-4.75+0.95*\k},\ylm-0.65);

\foreach \k in {8,9,10} {
    \node[texttok] (o\k) at ({-4.75+0.95*\k},\yout) {};
    \draw[flow] ({-4.75+0.95*\k},\ylm+0.65) -- ({-4.75+0.95*\k},\yout-0.31);
}
\node[anchor=south east] at (5.2,\yout+0.45) {{\bfseries ASR prediction:} \textquotedblleft Hello world, I \ldots\textquotedblright};

\draw[flow, rounded corners=4pt, dashed] (o10.east) -- ++(0.75,0) |- (i10.east);
\node[rotate=90, text=black!70] at (6.15,{(\yout+\ytok)/2}) {auto-regressive};
\end{tikzpicture}}
        \caption{Diagram of LLM-based ASR architecture. An acoustic encoder processes audio into latent tokens which are fed through an adapter into the language model which then auto-regressively generates text.}
        \label{fig:architecture_overview}
    \end{figure}

    This paper supplements that missing record. We build a $995$M-parameter ($\approx$$1$B) model that achieves SoTA performance as measured by word error rate (WER) on English ASR relative to public models of comparable scale ($1$B parameters or less). As seen in Figure \ref{fig:architecture_overview} and Table~\ref{tab:arch}, the architecture is composed of an acoustic encoder producing audio latents that are fed into a language model (LM) which generates the transcript. We detail the full training pipeline: pre-training of the acoustic encoder, SFT of a LM and modality adapter, and RL post-training via GRPO of the LM. For each stage we report the ablations behind our choices including alternatives that did not work. We restrict our scope to English ASR to isolate architecture and training-stage effects from multilingual data balancing effects. The resulting system reaches competitive-to-leading accuracy across a suite of nine read, presentation, web, meeting, and telephony speech evaluations. To our knowledge this is one of the first accounts of a frontier-class ASR model that provides this level of breakdown for every stage. 

    \begin{table}[t]
        \centering
        \caption{Architecture of the final system (Figure~\ref{fig:architecture_overview}): (a) acoustic encoder, (b) adapter, and (c) language model for the pre-trained and custom variants.}
        \label{tab:arch}
        \footnotesize
        \renewcommand{\arraystretch}{1.05}
        \setlength{\tabcolsep}{3pt}
        \begin{subtable}[t]{0.35\textwidth}
            \centering
            \caption{Encoder}
            \begin{tabular}{@{}ll@{}}
            \toprule
            Params & 375M \\
            Layers / dim / FFN & 36 / 896 / 2560 \\
            Heads & 8 \\
            Block & SwiGLU, RMSNorm \\
            Attention & QK-Norm, ALiBi \\
            Window & 200 frames \\
            Down-sampler & 3 conv, $k{=}5$ \\
            Channels & 512$\rightarrow$768$\rightarrow$896 \\
            Up-sample & $2\times$ (hidden) \\
            Frame rate & 12.5\,Hz \\
            Output & CTC, 1k wordpiece \\
            \bottomrule
            \end{tabular}
        \end{subtable}\hfill
        \begin{subtable}[t]{0.32\textwidth}
            \centering
            \caption{Adapter}
            \begin{tabular}{@{}ll@{}}
            \toprule
            Params & 24M \\
            Layers & 2 \\
            Heads $\times$ dim & $8 \times 128$ \\
            FFN dim & 2816 \\
            Attention & non-causal \\
            Window & 25 frames \\
            Position & ALiBi \\
            Final proj. & SwiGLU gate \\
            Output scale & matched to LM \\
            Prompt emb. & 8 \\
            \bottomrule
            \end{tabular}
        \end{subtable}\hfill
        \begin{subtable}[t]{0.29\textwidth}
            \centering
            \caption{Language Model}
            \begin{tabular}{@{}lcc@{}}
            \toprule
            & Pre-tr. & Custom \\
            \midrule
            Params & 596M & 575M \\
            Init & Qwen3 & random \\
            Layers & 28 & 36 \\
            Dim / FFN & \multicolumn{2}{c}{1024 / 3072} \\
            Heads (KV) & \multicolumn{2}{c}{16 (8)} \\
            Vocab & 152k & 8k \\
            \bottomrule
            \end{tabular}
        \end{subtable}
    \end{table}

\section{Related Work}
\label{sec:related}

    \noindent\textbf{Academic work.} Early audio LLMs such as SpeechGPT \citep{speechgpt} and SALMONN \citep{salmonn} established the use of pre-trained text LLMs with speech representations. Later work studied LLM-ASR more directly: \citet{SpeechRecLLM} ablated combinations of audio encoders and LLMs for ASR, \citet{efficientscaling} investigated multi-stage LLM-ASR training strategies, and \citet{grpoasr} explored RL for improving ASR robustness. These studies were conducted at smaller compute and data scales (90k hours for \citealt{grpoasr}, 10k hours for \citealt{efficientscaling}, and 1k hours for \citealt{SpeechRecLLM}) than frontier systems including ours, which oftentimes use millions of hours of speech to train their models.
    
    \noindent\textbf{Frontier systems.} Whisper \citep{whisper} remains the most influential ASR baseline, and Parakeet-TDT \citep{parakeet} demonstrated strong performance with efficient inference via the FastConformer-TDT architecture. Among LLM-based releases, Granite-Speech \citep{granite} trained its own CTC encoder, then froze it while jointly training an adapter and LoRA on a Granite LLM. Voxtral \citep{voxtral} built on an inherited Whisper encoder and Mistral LLM with pre-training, supervised fine-tuning, and preference alignment. Qwen3-ASR \citep{qwen3asr} pre-trained its own encoder and post-trained Qwen3-Omni with SFT and RL. These technical reports include limited ablations on their architecture and do not isolate which encoder, SFT, or RL design decisions drive their results.

\section{Data}
\label{sec:data}

    \noindent\textbf{Training data.} The bulk of our training data consists of 10M hours of English speech collected from licensed, publicly accessible sources. We pseudo-label the dataset by combining Whisper \citep{whisper} and Parakeet \citep{parakeet} hypotheses with ROVER \citep{rover}, with additional filtering on label confidence and for music. To augment this dataset, we combine several human-labeled datasets: LibriHeavy \citep{libriheavy} (50k hours), SPGISpeech \citep{spgi} (5k hours), CommonVoice \citep{commonvoice} (3.5k hours), VoxPopuli \citep{voxpopuli} (500 hours), and Fisher \citep{fisher} (2k hours). 
    
    Each successive stage in the training pipeline (i.e., pre-training, SFT, RL) relies on less data than the previous stage. As a result, we use a progressively higher proportion of human-labeled data at each stage, since our limited supply of human-labeled audio can cover a larger share of the smaller datasets required. For our main training run, encoder pre-training processes 48M hours of audio at a 98/2 pseudo-labeled to human-labeled ratio, SFT 1M hours at 70/30, and RL 6k hours of entirely human-labeled audio. 
    
    \noindent\textbf{Evaluation data.} We report a suite of 9 benchmarks spanning read speech (LibriSpeech, \citealp{librispeech}; WSJ Nov'92, \citealp{wsj}), talks \& lectures (VoxPopuli), crowd-sourced speech (CommonVoice; FLEURS, \citealp{fleurs}), meeting speech (CHiME-6, \citealp{chime6}), and telephony conversation (Hub5'00 CallHome, \citealp{ldc2002s09}; and Switchboard, \citealp{switchboard}). 
    
    For results, \textsc{dev-avg} is the average over a dev split of the dataset suite, while \textsc{test-avg} averages over a test split. Ablation tables report WER (\%) on LibriSpeech \textsc{dev-clean} and \textsc{dev-other} individually alongside \textsc{dev-avg}. Note that \textsc{dev-clean} and \textsc{dev-other} are two of the nine sets that \textsc{dev-avg} averages over. LibriSpeech is an intuitive reference point for performance as the most common ASR benchmark. Meanwhile, we analyze ablations via \textsc{dev-avg} because it can confirm if the performance holds across domains.

\section{Stage 1: Encoder Training}
    \label{sec:encoder}

The first stage pre-trains an acoustic encoder that compresses audio into a compact latent sequence for the language model to consume. We ablate three parts of the encoder's model architecture: the down-sampler, the transformer layers, and mechanisms that reduce dependence on absolute input length. With frame rate and parameter scale held fixed, these ablations isolate key parts of the model architecture rather than how much capacity or compression is available.

    \subsection{Setup}

        The encoder is a 375M-parameter transformer. Similar to Granite-Speech \citep{granite}, we choose a CTC objective to train the encoder \citep{ctc}. The input is 80-dimensional log-mel features at 10\,ms frame shift. A convolutional front-end reduces the frame rate to $12.5$\,Hz. Since the $12.5$\,Hz frame rate is close to the token rate of our 1k wordpiece vocabulary, we up-sample the encoder output by $2\times$ in hidden space, allowing multiple predicted tokens per frame. The transformer trunk is 36 layers with embedding dimension 896 and FFN dimension 2560. The layers use SwiGLU, RMSNorm, QK-Norm, ALiBi positional biases, and 200-frame ($16$\,s) windowed attention. Training uses AdamW with a peak learning rate (LR) of 2e-4 and cosine decay schedule. We use a per-GPU batch size of 3600\,seconds with no gradient accumulation. Due to cluster availability, the down-sampler ablation shown in Table~\ref{tab:downsampler} uses 8 H100s while the design ladder ablation shown in Table~\ref{tab:trunk} uses 16 H100s, so numbers are comparable within a table but not across them. All evaluation numbers are from greedy CTC decoding.
    
    \subsection{Experiments}
    \label{sec:encoder_exp}
            
        \noindent\textbf{Down-sampler architecture.} Table~\ref{tab:downsampler} sweeps down-sampler architectures. Frame stacking concatenates 8 consecutive inputs and projects them to the encoder's hidden size with a linear layer. The convolutional down-samplers use three layers with stride 2, widening the channel dimension from 512 to 768 to 896. Stacking has the worst performance. Both convolutional variants perform better, with Conv-5 approximately matching Conv-9, indicating that a wide kernel is not critical for performance. We use Conv-5 for all the following runs.

    \begin{table}[t]
        \caption{Down-sampler architecture sweep. We compare frame stacking against convolutional down-samplers to identify an effective way to reduce the encoder's frame rate.}
        \label{tab:downsampler}
        \centering
        \setlength{\tabcolsep}{4pt}
        \renewcommand{\arraystretch}{1.05}
        \footnotesize
        \begin{tabular}{lccc}
        \toprule
        & \multicolumn{2}{c}{LibriSpeech} & All 9 sets \\
        \cmidrule(lr){2-3}\cmidrule(lr){4-4}
        Configuration & \textsc{dev-clean} & \textsc{dev-other} & \textsc{dev-avg} \\
        \midrule
        Stacking & 4.03 & 9.53 & 14.37 \\
        Conv-9   & 2.91 & 7.05 & 12.02 \\
        Conv-5   & 2.86 & 7.06 & 11.89 \\
        \bottomrule
        \end{tabular}
    \end{table}

\begin{table}[t]
        \caption{Transformer trunk ablation. We build up from a Whisper-style baseline to a modernized transformer block, then test the cost of adapting the encoder for streaming.}
        \label{tab:trunk}
        \centering
        \setlength{\tabcolsep}{4pt}
        \renewcommand{\arraystretch}{1.05}
        \footnotesize
        \begin{tabular}{lccc}
        \toprule
        & \multicolumn{2}{c}{LibriSpeech} & All 9 sets \\
        \cmidrule(lr){2-3}\cmidrule(lr){4-4}
        Configuration & \textsc{dev-clean} & \textsc{dev-other} & \textsc{dev-avg} \\
        \midrule
        Baseline                   & 2.28 & 5.38 & 10.91 \\
        \;+ modernized transformer & 2.21 & 4.92 & 10.57 \\
        \;+ ALiBi                  & 2.07 & 5.03 & 10.50 \\
        \;+ 200-frame window       & 2.09 & 5.04 & 10.47 \\
        \;+ causal                 & 3.88 & 9.66 & 15.39 \\
        \bottomrule
        \end{tabular}
    \end{table}

\noindent\textbf{Transformer layer design.} Table~\ref{tab:trunk} presents cumulative additions to the base pre-norm transformer block (GELU FFNs, LayerNorm, sinusoidal position embeddings) used by Whisper, which many ASR models adopt as their encoder \citep{voxtral, efficientscaling}. The modernized block adds SwiGLU, RMSNorm, and QK-Norm, architectural choices increasingly common in modern LLMs \citep{qwen3} for training stability, and improves average WER (\textsc{dev-avg}) by 0.34\% absolute.

\noindent\textbf{Length invariance mechanisms.} ALiBi removes dependence on absolute position, while 200-frame windowed attention bounds the relative distances attention must generalize over. As seen in Table~\ref{tab:trunk}, adding these two leaves accuracy relatively unchanged. These additions are nonetheless useful since they bound attention cost and make the encoder insensitive to out-of-distribution input lengths, desirable properties for a standalone CTC model. Training instead for streaming transcription, with causal convolutions in the down-sampler and causal masking in attention, degrades \textsc{dev-avg} by 4.92\% absolute.

\section{Stage 2: Supervised Fine-Tuning}
    \label{sec:sft}
    The second stage attaches a language model (LM) to the pre-trained encoder through an adapter and fine-tunes the system for the transcription task. We sweep three parts of this design space: the adapter architecture, what parameters to train, and the choice of LM itself, including how much its text pre-training contributes at this scale. 

\subsection{Setup}
    
        The decoder stage consists of a decoder language model (LM) and an adapter that maps the encoder's output into the decoder's latent space. The adapter is a 2-layer transformer with ALiBi, 25-frame windowed attention, and a gated final projection. A randomly initialized adapter emits activations whose scale is unrelated to the decoder's text embedding distribution, and the mismatch dominates early training. Therefore, for pre-trained decoders, we initialize the adapter's output projection so that its activation norm matches that of the decoder's embedding table. We prepend 8 learnable prompt embeddings to the audio sequence. The model is trained with next-token cross-entropy on the transcript. We use a per-GPU batch size of 500\,seconds with no gradient accumulation. Due to cluster availability, the sweep in Table~\ref{tab:adapter} uses 8 H100s while Table~\ref{tab:sft} uses 16 H100s, so numbers are comparable within a table but not across them. All performance is measured with greedy decoding. 

    \subsection{Experiments}
        \label{sec:sft_exp}
        
\noindent\textbf{Adapter design.} 
Table~\ref{tab:adapter} sweeps the adapter, trained at LR 5e-5 while freezing the encoder and fully fine-tuning Qwen3-0.6B as the decoder.
    \begin{table}[t]
        \centering
        \caption{Adapter architecture ablations. We study how attention scope, projection design, and learnable prompt embeddings in the adapter affect the encoder-to-decoder handoff.}
        \label{tab:adapter}
        \setlength{\tabcolsep}{4pt}
        \renewcommand{\arraystretch}{1.05}
        \footnotesize
        \begin{tabular}{lccc}
            \toprule
            & \multicolumn{2}{c}{LibriSpeech} & All 9 sets \\
            \cmidrule(lr){2-3}\cmidrule(lr){4-4}
            Configuration & \textsc{dev-clean} & \textsc{dev-other} & \textsc{dev-avg} \\
            \midrule
            Causal                  & 2.06 & 4.53 & 9.12 \\
            \;+ 25 Window           & 2.03 & 4.37 & 9.07 \\
            Non-causal              & 2.05 & 4.54 & 9.21 \\
            \;+ 25 Window           & 2.01 & 4.32 & 8.94 \\
            \;+ SwiGLU Final        & 1.89 & 4.15 & 8.87 \\
            \;+ 8 prompt embeddings & 1.90 & 4.33 & 8.77 \\
            \bottomrule
        \end{tabular}
    \end{table}
We first vary the scope of adapter attention. Restricting attention to a 25-frame window helps uniformly for both causal and non-causal variants, with non-causal windowed best overall. We attribute this to the CTC encoder's output already being aligned, which makes temporal locality a useful inductive bias for the adapter. A SwiGLU final projection, which enables input-dependent feature modulation, yields a small gain of 0.07\% on \textsc{dev-avg}; we adopt it because it adds few parameters and improves both LibriSpeech splits. Adding eight learnable prompt embeddings gives an additional gain of 0.10\% and provides learned conditioning for the decoder.

\noindent\textbf{Fine-tuning scope.} 
Panel (a) of Table~\ref{tab:sft} asks how much of the pre-trained encoder and language model to update for our task, using Qwen3-0.6B and the best adapter configuration from Table~\ref{tab:adapter}. LoRA is applied at $r{=}128$ to all attention and MLP projections with dropout 0.05 and LR 5e-5; full fine-tuning uses LR 1e-5. Full fine-tuning outperforms LoRA by 0.28\% on \textsc{dev-avg}: consuming a new modality likely shifts the decoder's input distribution too far for a low-rank update to fully capture. Unfreezing the encoder helps further still. Trained at LR 2.5e-6, it contributes a further 0.39\% on \textsc{dev-avg}, indicating that the encoder still needs joint adaptation. The gain is not uniform: read speech regresses (+0.12\% WER \textsc{dev-clean}, +0.35\% WER \textsc{dev-other}), suggesting that joint fine-tuning trades some clean-speech performance for broader domain robustness.

\begin{table}[t]
        \centering
        \caption{Decoder-stage ablations. Panel (a) studies how much of the pre-trained encoder and language model to update during SFT. Panel (b) studies the role of decoder scale and text pre-training.}
        \label{tab:sft}
        \setlength{\tabcolsep}{4pt}
        \renewcommand{\arraystretch}{1.05}
        \footnotesize
        \begin{tabular}{lccc}
            \toprule
            & \multicolumn{2}{c}{LibriSpeech} & All 9 sets \\
            \cmidrule(lr){2-3}\cmidrule(lr){4-4}
            Configuration & \textsc{dev-clean} & \textsc{dev-other} & \textsc{dev-avg} \\
            \midrule
            \multicolumn{3}{l}{\textit{(a) Which parameters to train}?} \\
            \midrule
            LoRA, Frozen encoder    & 1.98 & 4.21 & 8.90 \\
            Full FT, Frozen encoder & 1.64 & 3.63 & 8.62 \\
            Full FT, Trainable encoder & 1.76 & 3.98 & 8.23 \\
            \midrule
            \multicolumn{3}{l}{\textit{(b) Which language model to use?}} \\
            \midrule
            SmolLM2-135M            & 1.91 & 4.39 & 9.37 \\
            Qwen3-0.6B              & 1.76 & 3.98 & 8.23 \\
            Qwen3-1.7B              & 1.69 & 3.53 & 7.31 \\
            Qwen3-0.6B, Random init & 1.87 & 3.94 & 8.61 \\
            Custom, Random init & 1.63 & 3.70 & 8.55 \\
            \bottomrule
        \end{tabular}
    \end{table}

\noindent\textbf{Language model choice.}
        Panel (b) of Table~\ref{tab:sft} sweeps pre-trained LMs of 135M, 0.6B, and 1.7B parameters, fully fine-tuning both the encoder and the LM. Scale behaves as expected: SmolLM2-135M \citep{smollm} loses 1.14\% on \textsc{dev-avg} against Qwen3-0.6B \citep{qwen3}, while Qwen3-1.7B gains 0.92\%. A randomly initialized Qwen3-0.6B trained entirely during the SFT stage loses 0.38\% on \textsc{dev-avg} compared to its pre-trained counterpart. Since small LMs allocate a large share of their parameters to vocabulary (Qwen3-0.6B's tied input-embedding/output matrix for its 151,936-token vocabulary is roughly 25\% of the model), we shrink the vocabulary to 8k BPE tokens and reallocate the freed 147M parameters to depth (28 to 36 layers). This randomly initialized custom decoder loses 0.32\% on \textsc{dev-avg} compared to the pre-trained baseline. These results suggest that a pre-trained LLM is not a prerequisite for strong ASR performance at this scale. An inherited language model remains valuable for adjacent features such as translation or contextual biasing, but for pure transcription it constrains downstream design choices, and dropping it costs a little in accuracy while buying considerable design freedom.

\section{Stage 3: RL Post-training}
    \label{sec:rl}
        Our final stage applies reinforcement learning with GRPO \citep{grpo} to the SFT checkpoint, using negative WER as the reward. We ablate parameters that govern sampling exploration and regularization.

    \subsection{Setup}
        From a modeling perspective, RL post-training can close the domain gap between teacher-forced training and auto-regressive inference. Specifically for ASR, it helps to reduce hallucinations and improve generation quality~\citep{qwen3asr, grpoasr}. GRPO works by sampling a group of candidate transcripts, or rollouts, for each utterance at non-zero temperature. Each rollout's reward is its negative word error rate and its advantage is its normalized reward relative to its own group. The policy is updated to make better-than-average rollouts (i.e., high advantage) more likely and worse-than-average ones less likely.
        
        Specifically, we draw $K{=}8$ rollouts per utterance with a batch size of $B{=}3$ utterances per rank. The resulting advantage is applied to every token of its rollout, while importance ratios and clipping are token-level. Both the policy gradient and the KL term are reduced identically: a per-token mean within each rollout, then an unweighted mean over the $B{\cdot}K$ rollouts. All ablations start from the Qwen3-0.6B full fine-tuned, trainable-encoder checkpoint of Table~\ref{tab:sft}(a) and are trained on 8 H100s to 10k steps.
        
    \subsection{Experiments}
        RL performance reflects a trade-off between sampling exploration and regularization. Sampling widens the policy's output distribution, since a group whose rollouts all score alike yields no relative advantage and therefore no gradient. Regularization pulls the other way, bounding how far the policy may move from its SFT behavior. Table~\ref{tab:rlablations} addresses each. The two panels share a pivot run (temperature 0.8, SpecAugment, no auxiliary loss, KL 0.01) appearing as the last row of (a) and the first of (b).

    \begin{table}[t]
        \centering
        \caption{RL ablations. Panel (a) studies how sampling exploration affects RL post-training. Panel (b) studies how regularization against the SFT reference policy affects it.}
        \label{tab:rlablations}
        \setlength{\tabcolsep}{4pt}
        \renewcommand{\arraystretch}{1.05}
        \footnotesize
        \begin{tabular}{lccc}
        \toprule
        & \multicolumn{2}{c}{LibriSpeech} & All 9 sets \\
        \cmidrule(lr){2-3}\cmidrule(lr){4-4}
        Configuration & \textsc{dev-clean} & \textsc{dev-other} & \textsc{dev-avg} \\
        \midrule
        \multicolumn{3}{l}{\textit{(a) What sampling temperature to use?}} \\
        \midrule
        \quad 0.3 & 1.62 & 3.71 & 8.19 \\
        \quad 0.6 & 1.57 & 3.62 & 8.05 \\
        \quad 0.8 & 1.58 & 3.57 & 8.02 \\
        \quad\quad +SpecAug & 1.62 & 3.71 & 7.67 \\
        \midrule
        \multicolumn{3}{l}{\textit{(b) How much to regularize against the SFT policy?}} \\
        \midrule
        \quad No SFT auxiliary loss & & \\
        \quad\quad KL 0.01 & 1.62 & 3.71 & 7.67 \\
        \quad\quad KL 0.05 & 1.65 & 3.63 & 7.69 \\
        \quad SFT auxiliary loss & & \\
        \quad\quad KL 0.01 & 1.62 & 3.72 & 7.88 \\
        \quad\quad KL 0.05 & 1.60 & 3.67 & 7.86 \\
        \bottomrule
        \end{tabular}
    \end{table}

        \noindent\textbf{Sampling temperature and domain randomization.} Panel (a) of Table~\ref{tab:rlablations} shows that sampling temperatures of 0.3, 0.6, and 0.8 give \textsc{dev-avg} of 8.19\%, 8.05\% and 8.02\%. Most of the gain comes from 0.3 to 0.6, as at 0.3 the rollouts are too similar for group-relative advantages to carry signal. We then additionally apply SpecAugment \citep{specaug} to the audio as domain randomization to increase robustness, yielding a large improvement of 0.35\% on \textsc{dev-avg}. 
        
        \noindent\textbf{KL and auxiliary loss.} The SFT auxiliary loss adds a cross-entropy loss against the ground-truth, intended to stop the policy drifting from capabilities established during SFT. Panel (b) of Table~\ref{tab:rlablations} shows that the addition of this SFT auxiliary loss is harmful, costing 0.21\% and 0.17\% on \textsc{dev-avg} at KL 0.01 and 0.05 respectively. The KL penalty, a per-token $k_3$ estimate against the frozen SFT reference on the sampled sequences, is comparatively inert between 0.01 and 0.05 for no SFT auxiliary loss; we keep 0.01.
        
        Read together, the key factor in our setup is getting varied signal into the update, not preventing the policy from diverging. Our best RL configuration improves \textsc{dev-avg} by 0.56\% over SFT.

        \noindent\textbf{RL versus continued SFT.} To test whether RL's gain comes from further training or from the RL data itself, Table~\ref{tab:rlvssft} compares RL with continued supervised training on the same data. This experiment starts from an earlier SFT checkpoint than the rest of the paper, so its baseline differs from Table~\ref{tab:sft}. Continued SFT improves \textsc{dev-clean} and \textsc{dev-other} but degrades \textsc{dev-avg} by 0.96\%, while RL improves \textsc{dev-avg} by 0.35\%. RL does not improve \textsc{dev-clean}, but it avoids the cross-domain degradation. This result suggests the benefit of RL is not explained by exposure to its training data.

    \begin{table}[t]
        \centering
        \caption{RL versus continued SFT. Both are trained on the RL data mix, starting from an earlier SFT checkpoint than the one used elsewhere in this section, so the baseline differs from Table~\ref{tab:sft}. Numbers are comparable within this table but not across tables.}
        \label{tab:rlvssft}
        \setlength{\tabcolsep}{4pt}
        \renewcommand{\arraystretch}{1.05}
        \footnotesize
        \begin{tabular}{lccc}
        \toprule
        & \multicolumn{2}{c}{LibriSpeech} & All 9 sets \\
        \cmidrule(lr){2-3}\cmidrule(lr){4-4}
        Configuration & \textsc{dev-clean} & \textsc{dev-other} & \textsc{dev-avg} \\
        \midrule
        SFT checkpoint  & 1.77 & 4.04 & 8.43 \\
        \;+ Continued SFT & 1.45 & 3.40 & 9.39 \\
        \;+ RL          & 1.77 & 3.90 & 8.08 \\
        \bottomrule
        \end{tabular}
    \end{table}

\begin{table}[t]
        \centering
        \caption{English ASR results (WER, \%) on our 9-benchmark test suite. \textsc{Ours} reports our model after each training stage (CTC, SFT, RL) with either the Pretrained (Qwen3-0.6B) or Custom decoder, against released Whisper, Qwen3-ASR, Parakeet-TDT, and Canary baselines. Our best configuration is competitive with frontier systems of 1B params or less, outperforming both Parakeet-TDT versions, Canary-1B-v2, and Qwen3-ASR-0.6B. \textsc{test-avg} is the unweighted average over all sets. All evaluations use greedy decoding with the Whisper normalizer.}
        \label{tab:results}
        \setlength{\tabcolsep}{3pt}
        \renewcommand{\arraystretch}{1.05}
        \adjustbox{max width=\textwidth}{%
        \begin{tabular}{l ccccc ccccccc}
            \toprule
            & \multicolumn{5}{c}{\textit{Ours}}
            & \multicolumn{7}{c}{\textit{External baselines}} \\
            \cmidrule(lr){2-6}\cmidrule(lr){7-13}
                                             & CTC & \multicolumn{2}{c}{SFT} & \multicolumn{2}{c}{RL} & \multicolumn{2}{c}{Whisper} & \multicolumn{2}{c}{Qwen3-ASR} & \multicolumn{2}{c}{Parakeet} & Canary \\
            \cmidrule(lr){2-2}\cmidrule(lr){3-4}\cmidrule(lr){5-6}\cmidrule(lr){7-8}\cmidrule(lr){9-10}\cmidrule(lr){11-12}\cmidrule(lr){13-13}
                                             & & Pretrained & Custom & Pretrained & Custom & large-v3 & large-v3-turbo & 0.6B & 1.7B & TDT v2 & TDT v3 & 1b-v2 \\
            \midrule
            Total Parameters                       & 375M & 995M & 974M & 995M & 974M & 1.55B & 0.8B & 0.9B & 2.0B & 0.6B & 0.6B & 1.0B \\
            \midrule
            \multicolumn{13}{l}{\textit{Read speech}} \\
            \quad \texttt{test-clean}        & 2.34 & 1.49 & 1.45 & 1.51 & 1.40 & 1.98 & 2.05 & 2.12 & 1.62 & 1.68 & 1.93 & 2.20 \\
            \quad \texttt{test-other}        & 5.09 & 3.29 & 2.95 & 3.28 & 2.97 & 3.92 & 4.24 & 4.46 & 3.39 & 3.19 & 3.59 & 3.58 \\
            \quad \texttt{nov92}             & 3.63 & 3.38 & 3.34 & 3.43 & 3.24 & 3.32 & 3.68 & 2.80 & 2.53 & 3.47 & 4.15 & 3.92 \\
            \midrule
            \multicolumn{13}{l}{\textit{Talks \& lectures}} \\
            \quad \texttt{voxpopuli-en}      & 8.23 & 6.25 & 6.24 & 6.21 & 6.04 & 8.27 & 9.41 & 6.93 & 6.10 & 5.78 & 5.95 & 5.96 \\
            \midrule
            \multicolumn{13}{l}{\textit{Crowdsourced speech}} \\
            \quad \texttt{commonvoice-en}    & 14.82 & 9.21 & 8.94 & 8.90 & 8.88 & 10.96 & 12.90 & 9.44 & 7.20 & 8.60 & 8.31 & 8.45 \\
            \quad \texttt{fleurs-en}            & 7.88 & 6.02 & 6.20 & 6.02 & 6.17 & 9.23 & 9.61 & 5.93 & 4.88 & 5.83 & 6.53 & 6.14 \\
            \midrule
            \multicolumn{13}{l}{\textit{Meetings}} \\
            \quad \texttt{chime6}            & 26.79 & 26.31 & 25.95 & 24.36 & 24.54 & 28.06 & 28.55 & 22.29 & 20.11 & 26.24 & 25.33 & 31.28 \\
            \midrule
            \multicolumn{13}{l}{\textit{Telephone conversations}} \\
            \quad \texttt{hub05-callhome}    & 10.73 & 9.79 & 9.64 & 9.33 & 8.90 & 13.96 & 13.36 & 9.84 & 8.76 & 10.94 & 10.35 & 12.58 \\
            \quad \texttt{hub05-switchboard} & 8.35 & 8.23 & 8.18 & 7.02 & 6.87 & 12.81 & 12.37 & 7.22 & 6.67 & 8.23 & 9.38 & 10.49 \\
            \midrule
            \textbf{\textsc{test-avg}}       & 9.76 & 8.22 & 8.10 & 7.78 & 7.67 & 10.28 & 10.69 & 7.89 & 6.81 & 8.22 & 8.39 & 9.40 \\
            \bottomrule
        \end{tabular}}
    \end{table}

\section{Main Results}
\label{sec:results}
    Having identified strong architecture and training choices at each stage, we scale the full training pipeline on 64 H100s with the batch size increased proportionally to rank count, and ask whether the result is competitive with frontier systems. This yields two models with different language models: pre-trained Qwen3-0.6B and our custom $8$k-vocabulary, $36$-layer decoder. Table~\ref{tab:results} reports the results.

    \noindent\textbf{Performance.}
    Our best configuration, \textit{RL Custom}, reaches 7.67\% \textsc{test-avg} WER. This is ahead of Parakeet-TDT v2 and v3 by 0.55\% and 0.72\%, ahead of Canary-1b-v2 by 1.73\%, and ahead of Qwen3-ASR-0.6B (0.9B params) by 0.22\%, \textbf{currently one of the strongest sub-1B ASR models.} Only Qwen3-ASR-1.7B (2.0B params), at roughly twice the parameter count, remains ahead by 0.86\%. These comparisons concern English ASR: several models are multilingual or support translation, capabilities our model does not target. This performance compounds improvements from each stage. Our CTC encoder alone is ahead of Whisper large-v3 and large-v3-turbo, systems 4$\times$ and 2$\times$ its size. SFT on the combination of our encoder and custom decoder brings WER down to 8.10\%, a 1.66\% absolute or 17.0\% relative decrease. Lastly, RL further improves WER by 0.43\% absolute or 5.3\% relative. In total, the multi-stage pipeline yields a cumulative 2.09\% reduction from CTC encoder to post-trained model. 
    
    \noindent\textbf{Custom LM at scale.}
    Our custom decoder is better than the pre-trained Qwen3-0.6B decoder both after SFT (0.12\% better) and RL (0.11\% better). This inverts the smaller-scale ablation in Section~\ref{sec:sft_exp}, where the pre-trained decoder was ahead. This result suggests that the custom decoder with its random initialization and a deeper network needs more data and training scale to converge.
    
\section{Conclusion}
\label{sec:conclusion}
    We presented a complete training pipeline (pre-training, SFT, and RL) for building a frontier-class LLM-based ASR system, along with the ablations behind design decisions. The resulting 1-billion-parameter model is competitive with leading public ASR systems of comparable scale across a broad evaluation suite. We hope this level of detail serves as a useful reference for future work on LLM-based ASR.

\section*{Limitations}
Our work focuses on English ASR, and it does not study whether the architectural and training choices identified here generalize to multilingual ASR or related speech tasks such as translation. Furthermore, while we validate two final configurations at frontier training scale, the individual ablations are done at smaller scales due to compute availability, thus it is possible their findings may not general in larger regimes. Additionally, all results come from single training runs and we did not measure run-to-run variance, so small differences between configurations may not be meaningful. Finally, our evaluation focuses on recognition accuracy as measured by WER and does not investigate other factors such as inference efficiency or named entity recognition accuracy.

\bibliographystyle{plainnat}
\bibliography{ref}

\applefootnote{ \textcolor{textgray}{\sffamily Apple and the Apple logo are trademarks of Apple Inc., registered in the U.S. and other countries and regions.}}

\end{document}